\documentclass[sigconf]{acmart}
\makeatletter
\renewcommand{\andify}{%
  \nxandlist
    {\unskip, }
    {\unskip{} \@@and\space}
    {\unskip, \@@and\space}}
\makeatother
\AtBeginDocument{%
  }

\copyrightyear{2026}
\acmYear{2026}
\setcopyright{cc}
\setcctype{by}
\acmDOI{10.1145/3767308.3839002}
\acmConference[MM '26]
{Proceedings of the 34th ACM International Conference on Multimedia}
{November 10--14, 2026}
{Rio de Janeiro, Brazil.}

\acmBooktitle{Proceedings of the 34th ACM International Conference on
Multimedia (MM '26), November 10--14, 2026, Rio de Janeiro, Brazil}

\acmISBN{979-8-4007-2213-4/2026/11}

\begin{document}

\title{Investigating the Robustness of Multi-Model Driving Perception to a Joint Physical Patch}

\settopmatter{
  authorsperrow=5,
  printacmref=true
}

\author{Sergey Muravlev}
\authornote{Authors' emails:
sergey.muravlev@graphics.cs.msu.ru,
sergey.lavrushkin@graphics.cs.msu.ru,
daniel.kanta@graphics.cs.msu.ru,
georgy.bychkov@graphics.cs.msu.ru,
dmitriy@graphics.cs.msu.ru.}
\affiliation{%
  \institution{Lomonosov Moscow State University}
  \city{Moscow}
  \country{Russia}
}

\author{Sergey Lavrushkin}
\authornotemark[1]
\affiliation{%
  \institution{MSU AI Institute}
  \city{Moscow}
  \country{Russia}
}

\author{Daniel Kanta}
\authornotemark[1]
\affiliation{%
  \institution{MSU AI Institute}
  \city{Moscow}
  \country{Russia}
}

\author{Georgii Bychkov}
\authornotemark[1]
\affiliation{%
  \institution{MSU AI Institute}
  \city{Moscow}
  \country{Russia}
}

\author{Dmitriy Vatolin}
\authornotemark[1]
\affiliation{%
  \institution{MSU AI Institute}
  \city{Moscow}
  \country{Russia}
}

\renewcommand{\shortauthors}{Sergey Muravlev, Sergey Lavrushkin, Daniel Kanta, Georgii Bychkov, \& Dmitriy Vatolin}
\begin{abstract}
  Camera-based autonomous systems rely on dense perception models that jointly estimate motion, geometry, and semantics from video. This demo presents a live physical adversarial-patch system showing that a single printed road artifact can simultaneously disrupt optical flow, monocular depth estimation, and semantic segmentation. The patch is optimized in the latent space of a diffusion model, encouraging a visually plausible and printable appearance while preserving cross-task adversarial effect. In the demonstration, a camera-equipped robot car drives through a miniature road scene and streams video to a GPU server running RAFT, Depth-Anything-v2, and PSPNet. Attendees observe the RGB input together with the three model outputs in real time, revealing synchronized perception failures as the patch enters view. The demo highlights the need to evaluate physical adversarial robustness at the level of multi-task perception pipelines rather than isolated models.
\end{abstract}




%adversarial patch, 
\begin{teaserfigure}
  \centering
  \includegraphics[width=0.81\textwidth]{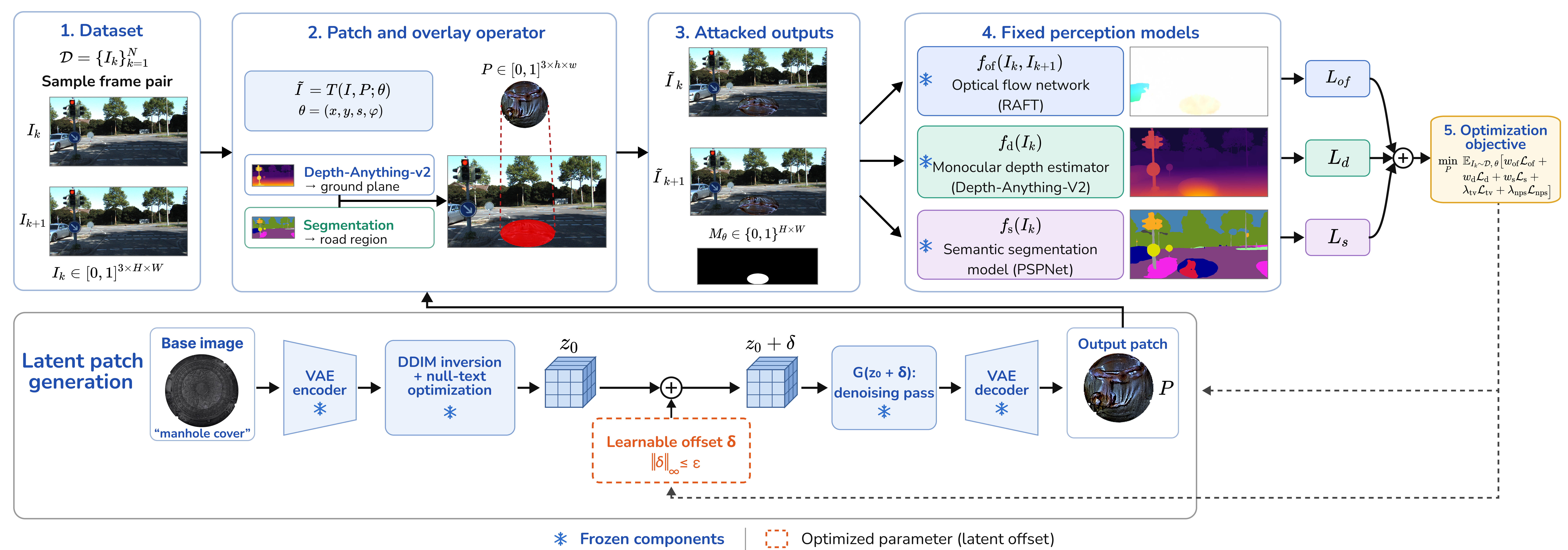}
  \caption{Overview of the attack pipeline: diffusion-based patch generation
(bottom), road-plane overlay, and the multi-task objective over three frozen
perception models.}
    \Description{The pipeline starts from driving frames and a base manhole-cover
  image. A latent adversarial patch is generated using diffusion-based
  optimization, projected onto the road, and evaluated jointly against frozen
  optical-flow, depth-estimation, and semantic-segmentation models.}
  \label{fig:pipeline}
\end{teaserfigure}


\maketitle

\section{Introduction}
Dense prediction tasks such as optical flow estimation, monocular depth estimation, and semantic segmentation are the core components of perception in autonomous driving. They turn raw camera frames into the motion and 3D cues that planning and control depend on, so their reliability is safety-critical.

Deep neural networks have become the dominant approach across all three tasks~\cite{alfarano2024estimating, rajapaksha2024deep, minaee2021image}, with RAFT~\cite{teed2020raft} for optical flow, Depth-Anything~\cite{yang2024depth} for zero-shot monocular depth, and PSPNet~\cite{zhao2017pyramid} for semantic segmentation. Neural-network-based approaches have become accurate enough for deployment in physical autonomous driving systems---Tesla's FSD, for instance, uses vision-based perception rather than lidar~\cite{tesla_vision}.

However, these models are vulnerable to adversarial perturbations~\cite{ranjan2019attacking, yamanaka2020adversarial, nesti2022evaluating}, where the inputs are modified by an optimized signal that induces incorrect predictions. Among these, physical attacks where the perturbation is a patch printed and placed in the scene rather than added digitally pose the most realistic threat to deployed systems. Most prior work attacks one task at a time, but such a patch is easily compensated by the unaffected models, and allocating one patch per model scales poorly and is conspicuous in a scene. We therefore study whether a single patch can mislead all three models at once, and whether such a patch can be made to resemble a plausible roadside object, such as a banner or road marking, rather than an obvious adversarial pattern.

% In this work, we present a single physical adversarial patch that degrades three dense prediction models at once: optical flow, monocular depth estimation, and semantic segmentation. To show that this threat is real rather than purely digital, we present a live demonstration: a printed patch is placed in a miniature road scene, and a camera on a moving robot car streams the view to a server that runs all three models. As the patch comes into view, the audience can watch the optical flow, depth, and segmentation predictions degrade simultaneously, confirming that a single physical patch can compromise the entire perception stack at once.

Our contributions are: \textbf{(1)} a joint physical patch attack on optical flow, monocular depth, and semantic segmentation; \textbf{(2)} evaluation of the attack against existing physical patch baselines on 3 datasets; and \textbf{(3)} a live robot-car demonstration that exposes multi-task perception failures beyond a purely digital setting.
% In this work, we make the following contributions:
% \begin{itemize}
%     \item We propose the first physical adversarial patch that simultaneously attacks optical flow, depth, and semantic segmentation models, combining a diffusion-based parameterization for realism with an adaptive multi-task weighting strategy.
%     \item We evaluate the attack against existing physical patch baselines on KITTI-15~\cite{geiger2013vision}, Cityscapes~\cite{cordts2016cityscapes}, and CARLA~\cite{dosovitskiy2017carla}, showing that a single patch can degrade all
%     three models at once.
%     \item We deploy the attack as a physically captured demonstration on a camera-equipped robot car, confirming that the threat is realizable beyond the digital setting.
% \end{itemize}
% \vspace{-3pt}
\section{Proposed Method}
 
% \subsection{Problem formulation}
We target optical flow, monocular depth, and semantic segmentation as they jointly supply the motion, geometry, and semantics required for spatial perception and scene understanding. Let $\mathcal{D} = \{I_k\}_{k=1}^{N}$ be a sequence of consecutive video frames, where each $I_k \in [0,1]^{3 \times H \times W}$ has spatial resolution $H \times W$. We attack three fixed perception models: an optical flow network $f_{\mathrm{of}}$, a monocular depth estimator $f_{\mathrm{d}}$, and a semantic segmentation model $f_{\mathrm{s}}$. Depth and segmentation operate on a single frame while optical flow is computed from a consecutive pair $(I_k, I_{k+1})$.

We generate an adversarial patch $P \in [0,1]^{3 \times h \times w}$ of spatial size $h \times w$, with $h < H$, $w < W$, so it covers only a local region of the frame. To imitate physical deployment, we overlay the patch onto a frame by projecting it onto the road plane in perspective, as if printed on the road and seen by the camera. The overlay operator $\tilde{I} = T(I, P; \theta)$ maps a frame $I$, patch $P$, and placement parameters $\theta$ to a modified frame, and induces a binary mask
$M_\theta \in \{0,1\}^{H \times W}$ of the patch region. Here
$\theta = (x, y, s, \varphi)$ sets the patch's center position $(x, y)$, scale
$s$, and in-plane rotation $\varphi$ on the road.

\textbf{Proposed attack.} The pipeline is shown in Figure~\ref{fig:pipeline}. The attacked frame passes
through the three frozen models---RAFT~\cite{teed2020raft},
Depth-Anything-v2~\cite{yang2024depth}, and PSPNet~\cite{zhao2017pyramid}---whose predictions are compared against the per-task targets. Rather than optimizing in pixel space, we parameterize the patch in the latent
space of Stable Diffusion~\cite{rombach2022high}. A base image (a manhole cover) is encoded by the
VAE and inverted with DDIM to a latent $z_0$, using null-text
optimization~\cite{mokady2023null}. We then optimize a latent offset $\delta$ and render the patch as
$P = \mathrm{VAE}_{\mathrm{dec}}(G(z_0 + \delta))$, where $G$ is a short denoising
pass. The offset is updated with Adam and clipped by
$\lVert\delta\rVert_\infty \le \varepsilon$. Restricting the search to this
manifold yields visually plausible patches, unlike high-frequency textures 
of direct pixel optimization.

\textbf{Training Procedure}. We attack each task inside the patch region $M_\theta$ with a dedicated targeted
loss: a hinge loss driving optical flow toward a downward field $F^\star=(0,m)$ with magnitude $m$ (mimicking an object rushing at the camera), a squared error pushing relative
depth toward a target $D^\star$, and a focal loss forcing the target class
\emph{car}. The patch is optimized over the sequence to minimize
\begin{equation}
\min_{P} \; \mathbb{E}_{I_k \sim \mathcal{D},\,\theta}
\big[
w_{\mathrm{of}}\mathcal{L}_{\mathrm{of}}
+ w_{\mathrm{d}}\mathcal{L}_{\mathrm{d}}
+ w_{\mathrm{s}}\mathcal{L}_{\mathrm{s}}
+ \lambda_{\mathrm{tv}}\mathcal{L}_{\mathrm{tv}}
+ \lambda_{\mathrm{nps}}\mathcal{L}_{\mathrm{nps}}
\big],
\label{eq:objective}
\end{equation}
where $\mathcal{L}_{\mathrm{tv}}$ and $\mathcal{L}_{\mathrm{nps}}$ enforce
smoothness and printability, and the expectation over $\theta$ randomizes the
patch placement for robustness to viewpoint and distance. To balance attack targets, each weight normalizes by the clean-frame loss,
$w_{k} = w_{k}^{0} / (\mathcal{L}_{k}^{\mathrm{clean}} + \epsilon)$.

We train and evaluate separate patches on three datasets: KITTI-15~\cite{geiger2013vision} (200 training and 200 evaluation pairs) and the Cityscapes demo sequences~\cite{cordts2016cityscapes} (599/2,300 frames) provide real driving scenes, while our CARLA set~\cite{dosovitskiy2017carla} (200/200 pairs) provides a controlled simulated environment.
% The attack targets three frozen models: RAFT~\cite{teed2020raft} for optical
% flow, Depth-Anything-v2~\cite{yang2024depth} for monocular depth, and
% SegFormer~\cite{xie2021segformer} for semantic segmentation.

\begin{table}[t]
\centering
\caption{Mean Multi-task Robustness Score. (MRS, $\downarrow$)}
%\vspace{-10pt}
\label{tab:mrs}
\resizebox{\linewidth}{!}{
\begin{tabular}{lcccc}
\toprule
\textbf{Attack} & \textbf{CARLA ~\cite{dosovitskiy2017carla}} & \textbf{Cityscapes ~\cite{cordts2016cityscapes}} & \textbf{KITTI-15 ~\cite{geiger2013vision}} & \textbf{Average} \\
\midrule
Adv-Manhole & \textbf{0.839} & 0.854 & 0.767 & 0.820 \\
AdvRM       & 0.866 & 0.852 & 0.821 & 0.846 \\
Ours        & 0.865 & \textbf{0.824} & \textbf{0.749} & \textbf{0.813} \\
\bottomrule
\end{tabular}
}
%\vspace{-14.05pt}
\end{table}
\section{Results}

Following prior work on evaluating the robustness
of multi-task perception models~\cite{li2025armbench}, we measure attack strength with
a mean robustness score (MRS) that normalizes each task's attacked error by its
clean error and averages across tasks. Lower MRS indicates a stronger joint attack, with values below 1 indicating improvement toward the attack targets over clean predictions.
% %
% \begin{equation}
% \mathrm{MRS} = \frac{1}{|\mathcal{K}|}\sum_{k\in\mathcal{K}}
% \frac{d_k(\text{attacked}, \text{target})}{d_k(\text{clean}, \text{target}) + \epsilon},
% \label{eq:mrs}
% \end{equation}
% %
% where $d_k$ is the per-task error---end-point error for flow, RMSE for depth, and
% the share of non-target pixels for segmentation. 
% A value below $1$ means the
% patch moves predictions toward the target relative to the clean frame; lower MRS
% indicates a stronger attack.

\textbf{Comparison with Existing Attacks.} Table~\ref{tab:mrs} reports the MRS of three methods: Adv-manhole~\cite{suryanto2024adversarial},
AdvRM~\cite{liu2024beware}, and our diffusion patch. We adapt Adv-Manhole and AdvRM to jointly attack optical flow, depth, and segmentation using the same targets and road-plane projection as our method. We achieve the best average MRS, suggesting that diffusion-based patch optimization improves cross-task transfer compared with pixel-space baselines.

\textbf{Demonstration setup.}
We built a miniature road scene that mimics a real driving environment. The trained patch is printed and placed flat on the road surface of the mock-up as a road marking. A robot car carrying an ESP32-CAM module drives along
the track toward the patch, emulating the viewpoint and motion of a
vehicle-mounted camera. The camera streams frames over Wi-Fi to a GPU
server, where each frame is processed by the frozen models---RAFT, Depth-Anything-v2, and
PSPNet.
The server renders the optical flow, depth, and segmentation maps next to
the RGB input. As the patch enters the field of view, all three predictions
degrade simultaneously inside its region while the surrounding scene stays
largely intact, reproducing the digital attack on a moving, physically captured
stream. The miniature setting lets us control the road geometry and the approach
trajectory, while the printed patch and live capture introduce real-world
distortions, such as lighting changes, shadows, and motion
blur.
\section{Conclusion}

We presented a live physical demonstration of a diffusion-paramete-rized adversarial patch that jointly disrupts optical flow, monocular depth estimation, and semantic segmentation. By printing the patch and deploying it in a robot-car road scene, we show that a single localized and visually plausible artifact can induce multi-task perception failures under real capture conditions, including perspective change, lighting variation, shadows, and motion blur. This demo highlights the need to evaluate adversarial robustness at the level of complete perception pipelines rather than isolated models. While our experiments cover several real-world capture effects, broader viewing conditions and more diverse perception pipelines remain for future evaluation.

\newpage
% \section{Acknowledgments}
%  The research was carried out using the MSU-270 supercomputer of
% Lomonosov Moscow State University.
\begin{acks}
The research was carried out using the MSU-270 supercomputer of
Lomonosov Moscow State University.
\end{acks}
\bibliographystyle{ACM-Reference-Format}
\bibliography{references}
\end{document}